\documentclass[10pt,twocolumn,letterpaper]{article}

\usepackage{wacv}              

\usepackage{adjustbox}
\definecolor{wacvblue}{rgb}{0.21,0.49,0.74}
\usepackage[pagebackref,breaklinks,colorlinks,allcolors=wacvblue]{hyperref}

\def\wacvPaperID{8} 
\def\confName{WACV}
\def\confYear{2027}

\usepackage{pifont}

\usepackage{graphicx}
\usepackage{booktabs}

\usepackage{multirow}
\usepackage[table]{xcolor}
\usepackage{pifont} 

\usepackage[accsupp]{axessibility}  

\title{
Efficient Gaussian Image Initialization with Optimal Transport
}

\author{Hao Wang$^{1,4}$\thanks{Corresponding author.}, Ashish Bastola$^2$, Xin Li$^1$, Chaoyi Zhou$^2$, Xi Liu$^2$, Run Wang$^2$, Nanxiang Wang$^{1,3}$, \\Qian Jiang$^4$, Siyu Huang$^2$, and Yalin Wang$^{1}$\\\\
$^1$School of Computing and Augmented Intelligence, Arizona State University, Tempe, AZ, USA\\
$^2$School of Computing, Clemson University, Clemson, SC, USA\\
$^3$School of Engineering, University of Southern California, Los Angeles, CA, USA\\
$^4$Aztech Labs, Phoenix, AZ, USA\\
}

\begin{document}
\maketitle

\begin{abstract}

Anime post-production demands faithful preservation of fine line art and clean color boundaries. Gaussian image representations offer a continuous model of such content, yet efficient Gaussian image fitting requires allocating a limited primitive budget across smooth regions and fine contours. Importance sampling adapts this allocation to image content, but leaves the local arrangement of primitives unconstrained, allowing clusters and gaps to persist. We present an optimal transport (OT)-based initialization that jointly determines Gaussian positions and shapes through a single geometric map. A regular grid is transported towards an image importance density: its vertices define Gaussian centers, while the local deformation determines their scales and orientations. The map is computed using entropic OT on a coarse grid, without external training data or pretrained networks. We evaluate reconstruction quality and fitting efficiency on anime, illustration, and photographic benchmarks, together with controlled comparisons of initial layouts. 
Our results demonstrate that an established Gaussian rendering pipeline can still match the state-of-the-art reconstruction quality through improved initialization strategies.
Our code and product are available at:
\url{https://github.com/Aztech-Lab/OTSR}

\end{abstract}

\begin{figure}[htbp]
    \centering
    \centerline{\includegraphics[width=1\linewidth]{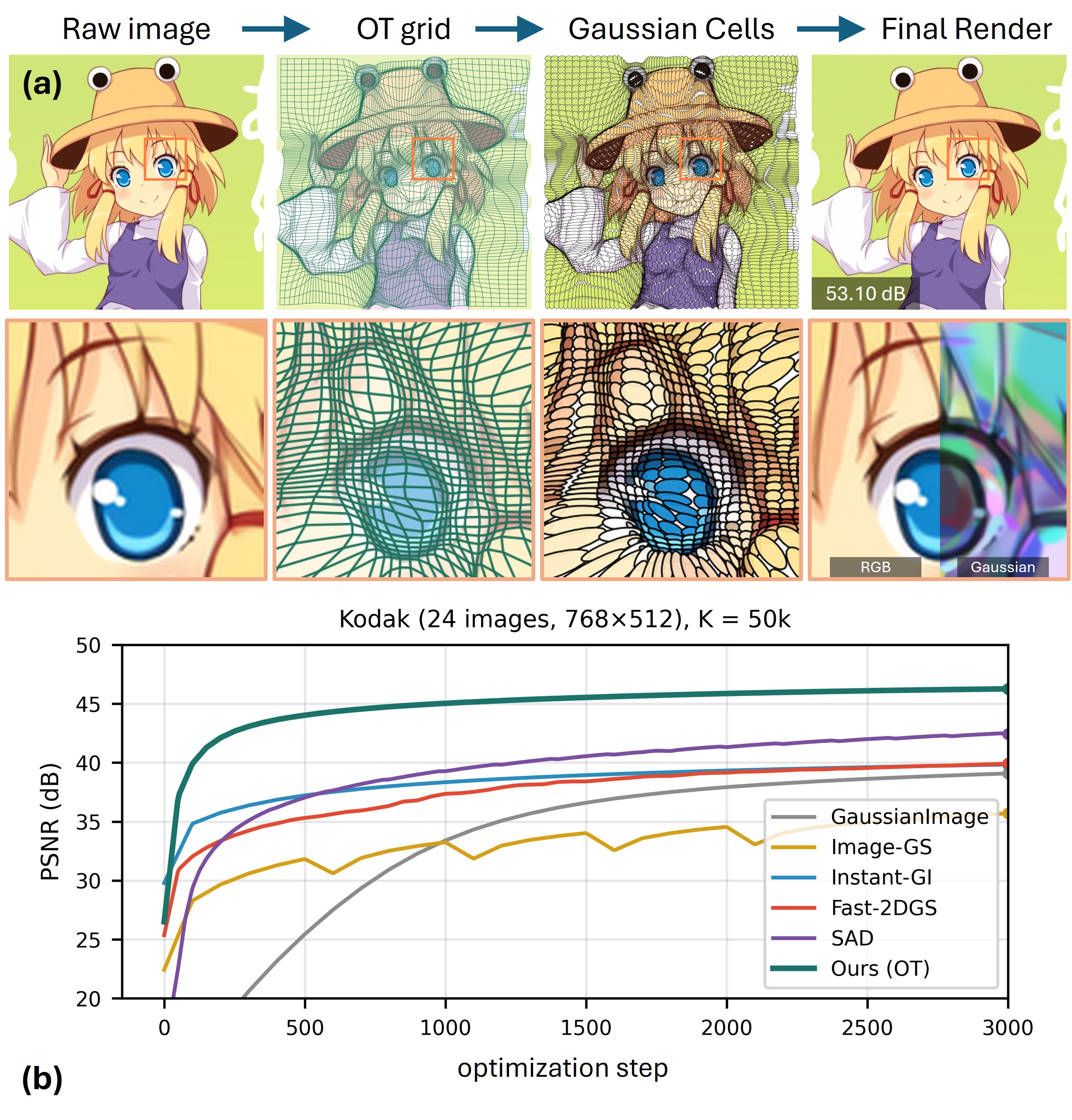}}
    \caption{Proposed OT-based Gaussian initialization. (a) OT optimization pipeline. (b) Performance comparison on Kodak.}
    \label{fig:cover}
\end{figure}

\section{Introduction}
\label{sec:intro}

Anime and illustration rely on sharp contours, thin strokes, and broad regions with nearly uniform color. Preserving such structures in upscaling is a key challenge in anime post-production. Inspired by 3D Gaussian splatting~\cite{kerbl2023gaussians}, recent Gaussian image representations model appearance using continuous primitives with adjustable positions, shapes, and colors~\cite{zhang2024gaussianimage,zhang2025imagegs}. 
Their adaptive geometry and efficient rendering provide a foundation for representing such content in a scalable way.

However, the reconstruction quality of a continuous image representation is mostly determined by its image construction strategy, specifically how a finite set of primitives is allocated to overall structures and fine details such as textures, making initialization an important step of Gaussian image fitting.
Existing Gaussian methods initialize primitives through random placement \cite{zhang2024gaussianimage}, importance sampling \cite{zhang2025imagegs}, or learned prediction~\cite{zeng2025instant,fast2dgs2026,kim2026ellipssiannet}. 
For instance, a gradient-based importance map guides the distribution of Gaussians toward edges and fine details, but independent sampling leaves their local arrangement unconstrained and does not determine suitable sizes or orientations. Subsequent fitting must therefore optimize both the spatial allocation and the attributes of individual primitives, requiring coordinated changes in position, shape, and color. Under a limited primitive budget, redundant clusters leave fewer Gaussians available to represent other structures, while correcting these allocations can require substantial optimization. A limited fitting budget may therefore prevent the representation from fully overcoming a poor initialization. 

Recent work on Soft Anisotropic Diagrams (SAD)~\cite{iinbor2026sad} suggests a promising direction for improving spatial allocation for continuous image representation. Their Voronoi-based construction organizes image contributions through adaptive spatial regions, achieving substantial gains in reconstruction quality and fitting efficiency over Gaussian baselines. 
Although SAD uses a different rendering formulation, its training-free initialization reaches better results even compared with learning-based initializations \cite{zeng2025instant,fast2dgs2026}.
These results highlight the potential of calculation-based methods for allocation and attribution, providing significant insights for Gaussian initialization in a geometric way. 

We therefore present an Optimal Transport (OT)-based initialization strategy for Gaussian image representations, as illustrated in Figure \ref{fig:map}. 
Drawing on OT formulations of adaptive mesh generation~\cite{brenier1991polar,budd2009adaptivity,budd2009parabolic}, we deform the mesh towards an image importance map, as shown in Figure \ref{fig:cover}. 
The transported points define Gaussian centers, while the local deformation determines their attributes, such as scales and orientations. 
An entropic solver computes the map on a coarse grid, without any external training data or pretrained networks \cite{iinbor2026sad}. 
Furthermore, we introduce a model-less upscaling method for Gaussian rendering, exploring how continuous primitives can support resolution-independent image reconstruction while maintaining fidelity at high magnification.
We evaluate the resulting construction through comparisons of reconstruction quality, fitting efficiency, and alternative initialization strategies. 

\section{Related work}\label{sec:2}

\subsection{Gaussian Image Representations}
GaussianImage~\cite{zhang2024gaussianimage} introduced images with additively blended 2D Gaussians optimized from random initialization. Image-GS~\cite{zhang2025imagegs} uses normalized blending, gradient-based importance sampling, and adaptive densification, while LIG~\cite{zhu2025lig} extends Gaussian representations to large images through levels of detail. GaussianSR~\cite{hu2025gaussiansr} and GSASR~\cite{chen2025gsasr} further use learned Gaussian representations for arbitrary-scale super-resolution. 

\subsection{Initialization and Allocation}
Existing methods allocate primitives through image statistics, structural priors, or learned predictions. 
EA-GI~\cite{eagi2026} partitions an image into regions of approximately equal entropy and initializes primitives uniformly within each region. Instant-GI~\cite{zeng2025instant} predicts a position field and Gaussian attributes, while Fast-2DGS~\cite{fast2dgs2026} samples positions from a predicted density and regresses their attributes before fine-tuning. EllipssianNet~\cite{kim2026ellipssiannet} learns image-guided Gaussian centers and covariances. Structure-guided allocation~\cite{structureguided2025} uses structural priors for initialization and regularizes Gaussian orientations using local image gradients.

\subsection{Other Continuous Representations}
SAD~\cite{iinbor2026sad} represents images with soft anisotropic diagrams, a differentiable relaxation of anisotropic Voronoi cells, and adapts the primitive set through densification and pruning. Editable image representations have also been studied through optimized gradient meshes~\cite{sun2007gradientmesh} and differentiable vector graphics rasterization~\cite{li2020diffvg}. More recently, B\'ezier Splatting~\cite{liu2025bezier}, CubicSplat~\cite{liu2026cubicsplat} and Gaussian-based line art vectorization~\cite{chen2026lineart} connect differentiable rendering with editable curve representations. 

\subsection{Optimal Transport in Meshing}
Quadratic optimal transport provides a way to redistribute spatial samples while minimizing transport displacement~\cite{brenier1991polar}. Moving-mesh methods use this principle to adapt a reference mesh to a prescribed density, with local deformation producing feature-dependent anisotropy~\cite{budd2009adaptivity,budd2009parabolic,budd2015geometry}. Capacity-constrained sampling~\cite{balzer2009capacity} and OT-based blue-noise methods~\cite{degoes2012bnot} similarly address spatial allocation through optimized point distributions. GaussianCube~\cite{zhang2024gaussiancube} uses OT to arrange fitted 3D Gaussians on a voxel grid for generative modeling. 

\subsection{Image Upscaling}
Bicubic convolution~\cite{keys1981cubic} and Lanczos filtering~\cite{duchon1979lanczos} enlarge images through fixed interpolation kernels, with edge transitions widening under magnification. Edge-directed methods improve local reconstruction through covariance estimation~\cite{li2001nedi}, morphological evolution~\cite{osher1990shock}, or gradient profile priors~\cite{sun2008gpp}. Related morphological sharpening operators select between local intensity extrema to steepen transitions~\cite{kramer1975toggle,schavemaker2000sharpening}.
Learned methods introduce image priors for reconstruction. ESRGAN~\cite{wang2018esrgan} uses adversarial and perceptual objectives, Real-ESRGAN~\cite{wang2021realesrgan} models complex degradations, and SwinIR~\cite{liang2021swinir} uses Transformer features. 
Continuous representations offer a complementary perspective.
LIIF~\cite{chen2021liif} queries learned features through a coordinate decoder, while GaussianSR~\cite{hu2025gaussiansr} uses learned Gaussian fields for arbitrary-scale reconstruction. 

\begin{figure}[htbp]
    \centering
    \includegraphics[width=\linewidth]{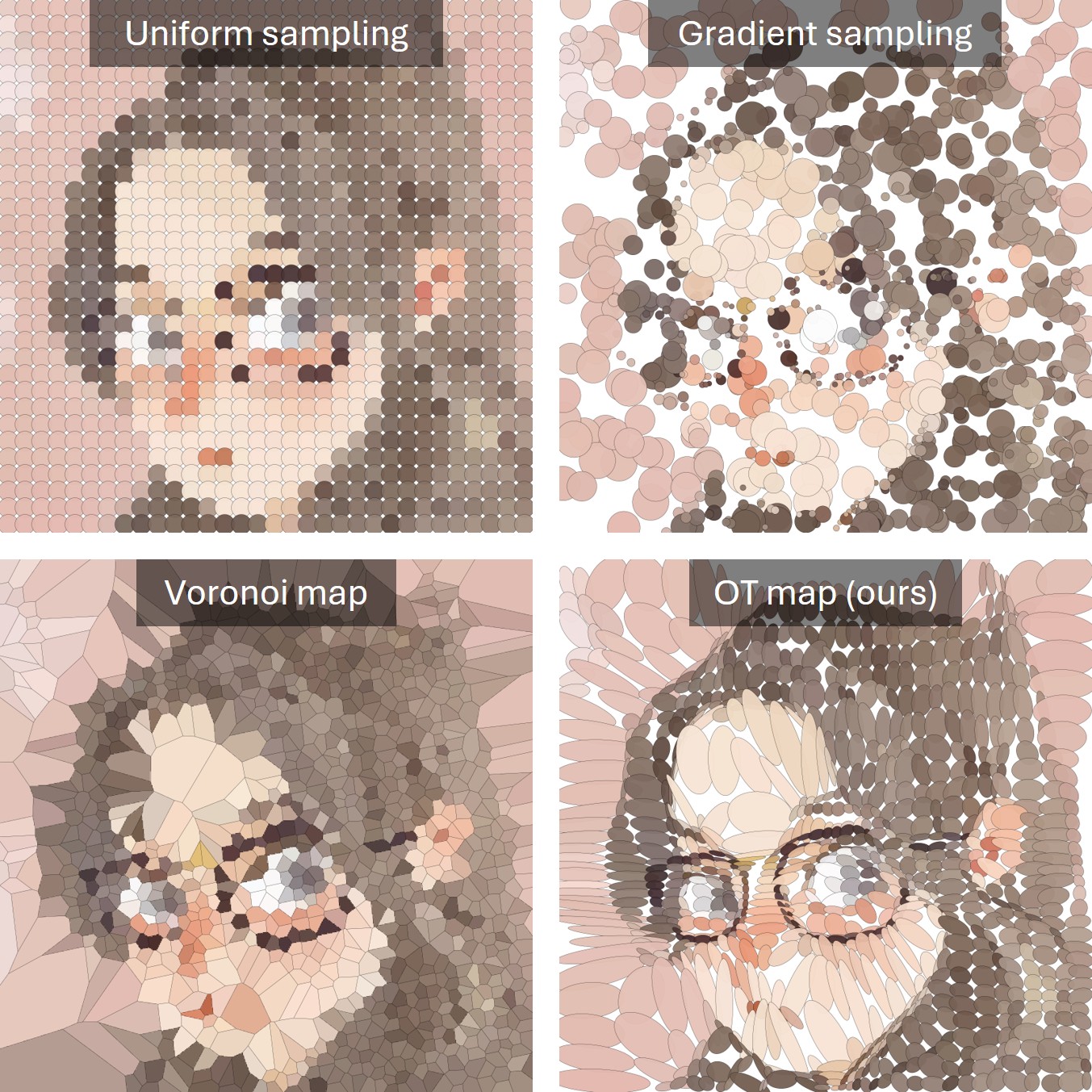}
    \caption{Spatial allocation before fitting. Top left: a uniform mesh with constant spacing. Top right: gradient sampling with local clusters and gaps. Bottom left: allocation visualized through a Voronoi partition. Bottom right: OT jointly adapts Gaussian positions, scales, and orientations to image structure.}
    \label{fig:map}
\end{figure}

\section{Methods}\label{sec:3}
Our framework constructs a Gaussian image by allocating a set of Gaussian primitives (Gaussians) and fitting their parameters to the input. Here we explain how these Gaussians form an image and how optimization guides their reconstruction.


\subsection{Gaussian Image Representation}
\label{sec:3.1}

Following Image-GS~\cite{zhang2025imagegs}, we represent an image $I$ of size $H \times W$ using $K$ 2D Gaussians with normalized blending:
\begin{equation}
\alpha_i(p)
=
\exp\left(
-\frac{1}{2}
(p-\mu_i)^\top\Sigma_i^{-1}(p-\mu_i)
\right).
\end{equation}
Each Gaussian has a center $\mu_i$, covariance $\Sigma_i$, color $c_i$ and positive weight $w_i$.
The image is then rendered by normalizing the weighted contributions:
\begin{equation}
    C(p) = \frac{\sum_i w_i\alpha_i(p)c_i}
    {\sum_i w_i\alpha_i(p)+\delta}.
    \label{eq:1}
\end{equation}
Here, $\delta$ is a small positive constant for numerical stability.
The centers determine spatial coverage, the covariances determine the extent and orientation of each primitive, and the colors and weights determine their appearance. We optimize these parameters by minimizing the mean squared reconstruction error,
\begin{equation}
\mathcal{L}_{\mathrm{fit}}
=
\frac{1}{HW}\sum_p
\lVert C(p)-I(p)\rVert_2^2,
\end{equation}
while keeping the number of Gaussians fixed.


\begin{figure}[htbp]
    \centering
    \includegraphics[width=\linewidth]{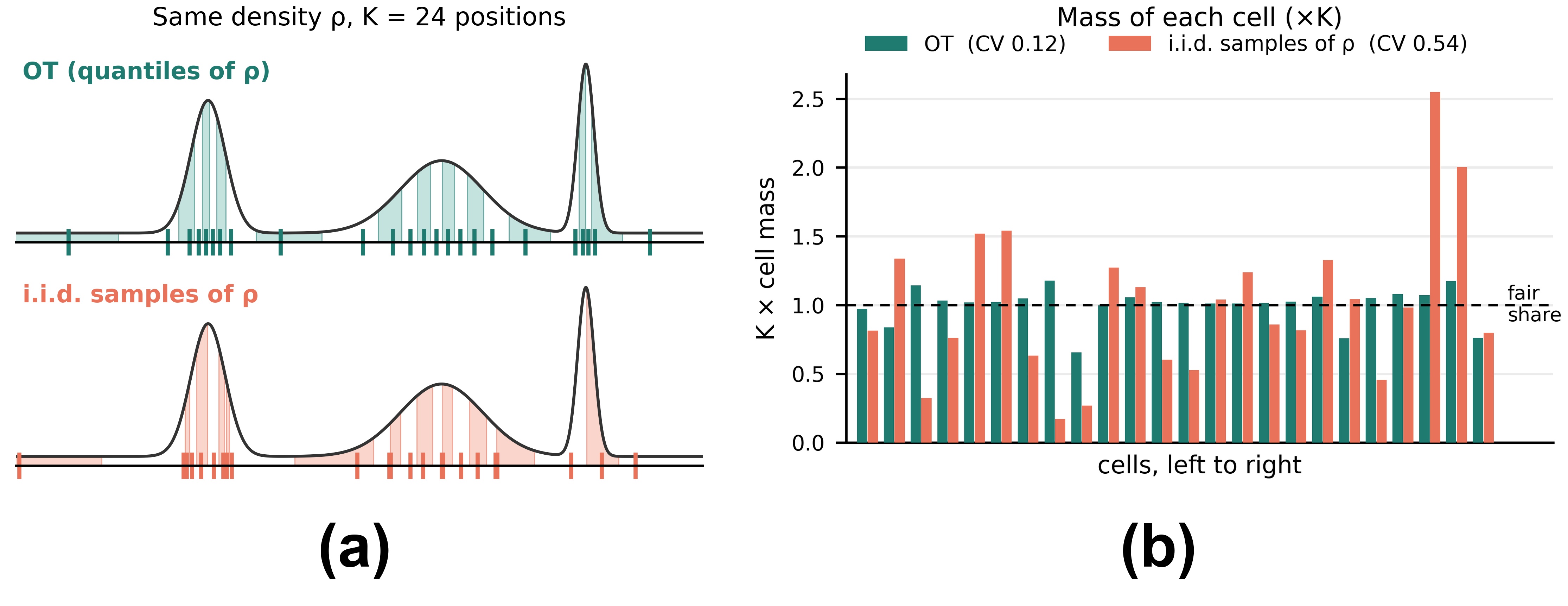}
    \caption{Different layouts under the same density. (a) OT quantile positions and independent samples for a 1-D density $\rho$, with $K=24$. (b) Importance mass within each nearest center cell, multiplied by $K$ to keep the mean share at 1.}
    \label{fig:theory}
\end{figure}

\begin{figure*}[htbp]
    \centering
    \includegraphics[width=1\textwidth]{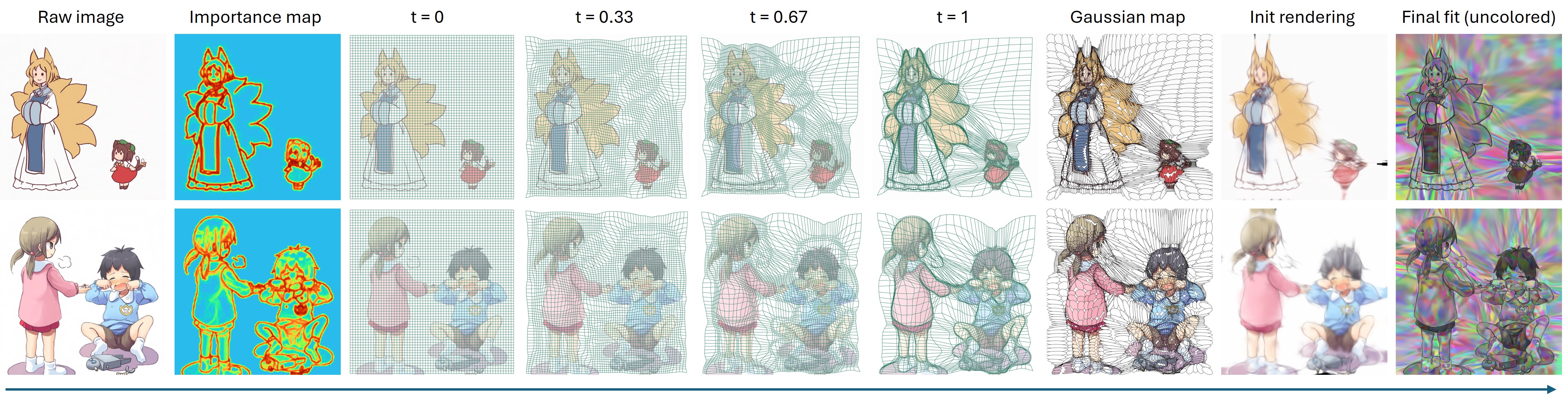}
    \caption{OT construction on two example images. From left to right: input image, importance density, reference mesh ($t=0$), intermediate deformations ($t=0.33,0.67$), transported mesh ($t=1$), initialized Gaussians, initial rendering, and fitted Gaussian visualization. The intermediate meshes illustrate the displacement interpolation $T_t=(1-t)\operatorname{Id}+tT$.}
    \label{fig:pipeline}
\end{figure*}

\subsection{Optimal Transport Initialization}
\label{sec:3.2}


Figure~\ref{fig:map} illustrates different spatial allocations. A uniform grid sampling provides regular coverage but uses the same spacing throughout the image. Gradient (importance) sampling concentrates centers around image structure, although independent samples can still create local clusters and gaps. The Voronoi partition visualizes allocation through spatial cells. Our OT construction instead provides Gaussian centers and shapes through a deformation of a uniform mesh.

The one-dimensional example in Fig.~\ref{fig:theory} compares OT placement with independent sampling under the same importance density $\rho$. Both allocate more points to high-density regions, yet OT places points at uniformly spaced quantiles of the target distribution, reducing the local variability introduced by independent sampling. In this example, OT yields more uniform importance masses across the cells assigned to each nearest center, demonstrating that a shared target density can produce substantially different local allocations.

Following the importance formulation of Image-GS~\cite{zhang2025imagegs}, we construct an importance density that combines the luma gradient magnitude with uniform coverage:
\begin{equation}
    \rho
    =
    \lambda\,\mathrm{Unif}_{\Omega}
    +
    (1-\lambda)
    \frac{|\nabla I|}{\sum|\nabla I|}.
    \label{eq:2}
\end{equation}
The gradient term allocates more Gaussians to edges and fine structures, while the uniform component maintains coverage of smooth regions.

We seek a transport map $T$ that transforms the uniform distribution $u$ into the importance density $\rho$ while minimizing the expected squared displacement:
\begin{equation}
    T^* = \arg\min_T
    \mathbb{E}_{x\sim u}
    \left[\|T(x)-x\|_2^2\right],
    \quad \mathrm{s.t.}\quad T_\#u=\rho.
    \label{eq:ot}
\end{equation}
The optimal map defines the initial Gaussian centers as $\mu_i=T^*(\xi_i)$, where $\{\xi_i\}$ denotes the regular reference mesh. As illustrated in Fig.~\ref{fig:pipeline}, the mesh contracts around important structures and expands across regions requiring fewer primitives.

The same deformation determines the initial shapes. Under a local linear approximation, an isotropic reference Gaussian with covariance $(\sigma_0h)^2\mathbf{I}_2$ is transformed through the Jacobian of the transport map:
\begin{equation}
    \Sigma_i = (\sigma_0h)^2 J_iJ_i^\top,
    \qquad J_i = \nabla T^*(\xi_i).
    \label{eq:4}
\end{equation}
Here, $h$ denotes the reference mesh spacing and $\sigma_0$ controls the initial Gaussian extent. Local compression and stretching therefore determine Gaussian scales and orientations together with their positions~\cite{budd2015geometry}.

We approximate the transport map through the barycentric projection of an entropic OT plan computed on a coarse grid using Sinkhorn iterations~\cite{cuturi2013sinkhorn,solomon2015convolutional}. The approximated map and its Jacobian are interpolated to the reference mesh. Colors are sampled from the input at the transported centers, and weights are initialized to one. The resulting Gaussians are subsequently fitted using the reconstruction objective in Sec.~\ref{sec:3.1}, with the number of primitives held fixed.

\subsection{Geometry-Aware Upscaling}
\label{sec:upscale}

As shown in Figure \ref{fig:pipeline}, the fitted Gaussians define a continuous image that can be rendered at arbitrary resolutions without refitting. 
However, direct upscaling also widens the smooth transitions inherited from the input. We therefore separate boundary geometry from its displayed sharpness.

Consider a vertical boundary at $x=a$. Its signed distance is
\begin{equation}
d(x,y)=x-a.
\end{equation}
The zero contour determines the boundary location, while a smooth transition around zero determines its appearance. Specifying this transition in output pixels allows the boundary to remain distinct under magnification, following the principle of distance-field rendering~\cite{green2007distance}.

In our case, the boundary location of color images was not provided. We estimate it from a locally normalized luminance field $t$, with $t=\tfrac12$ defining the candidate boundary. Near a vertical edge with approximately constant luminance slope $g>0$,
\begin{equation}
t(x,y)-\tfrac12 \approx g(x-a).
\end{equation}
Dividing by $g$ recovers the distance in the first example. 
More generally, a smooth curved boundary is locally approximated by a straight line, giving
\begin{equation}
d(x)\approx
\frac{t(x)-\tfrac12}{\|\nabla_{\mathrm{px}}t(x)\|},
\end{equation}
where the gradient is measured in output pixel coordinates. We use this approximate distance to smoothly blend the local colors on either side over a prescribed display width.

The Gaussian render supplies the continuous image from which the transition field is estimated. A shared blending coefficient is applied to all color channels, and local contrast limits changes in gently shaded regions. 
With this edge profile adaptation, we retain the fitted primitive geometry, while keeping consistent transition widths across upscale factors.

\section{Experiments}

Our method builds upon the Gaussian rendering engine of Image-GS~\cite{zhang2025imagegs}, extending its importance sampling strategy through optimal transport, we therefore adopt Image-GS as our primary baseline and further compare against GaussianImage~\cite{zhang2024gaussianimage}, Instant-GI~\cite{zeng2025instant}, Fast-2DGS~\cite{fast2dgs2026}, and SAD~\cite{iinbor2026sad} using their released implementations and default hyperparameters. 
The OT grid contains 256 cells along its longer dimension. 
We set $\sigma_0=0.6$ and select $\lambda$ between 0.1 and 0.3 according to the reference mesh spacing.
We use approximately 150 Sinkhorn iterations and compute the Jacobian through finite differences. 

We evaluate all methods on the 24 largest anime illustrations (by file size) from the DanbooRegion test set~\cite{zhang2020danbooregion}. As checks outside anime images, we also test all methods on the 24 Kodak photos (512p) to compare the performance on natural images~\cite{kodak}.
Furthermore, we use anime images of Image-GS (2048p)~\cite{zhang2025imagegs} for visualization and demonstration. 

We report PSNR at initialization and subsequent fitting checkpoints, alongside MS-SSIM~\cite{wang2003msssim} and LPIPS~\cite{zhang2018lpips} of the final reconstruction. 
All timed experiments use an NVIDIA RTX 4090 with GPU synchronization and include initialization. Budgets are matched by primitive count $K$; Instant-GI determines its own primitive count.

\begin{figure}[htbp]
\centering
\includegraphics[width=\linewidth]{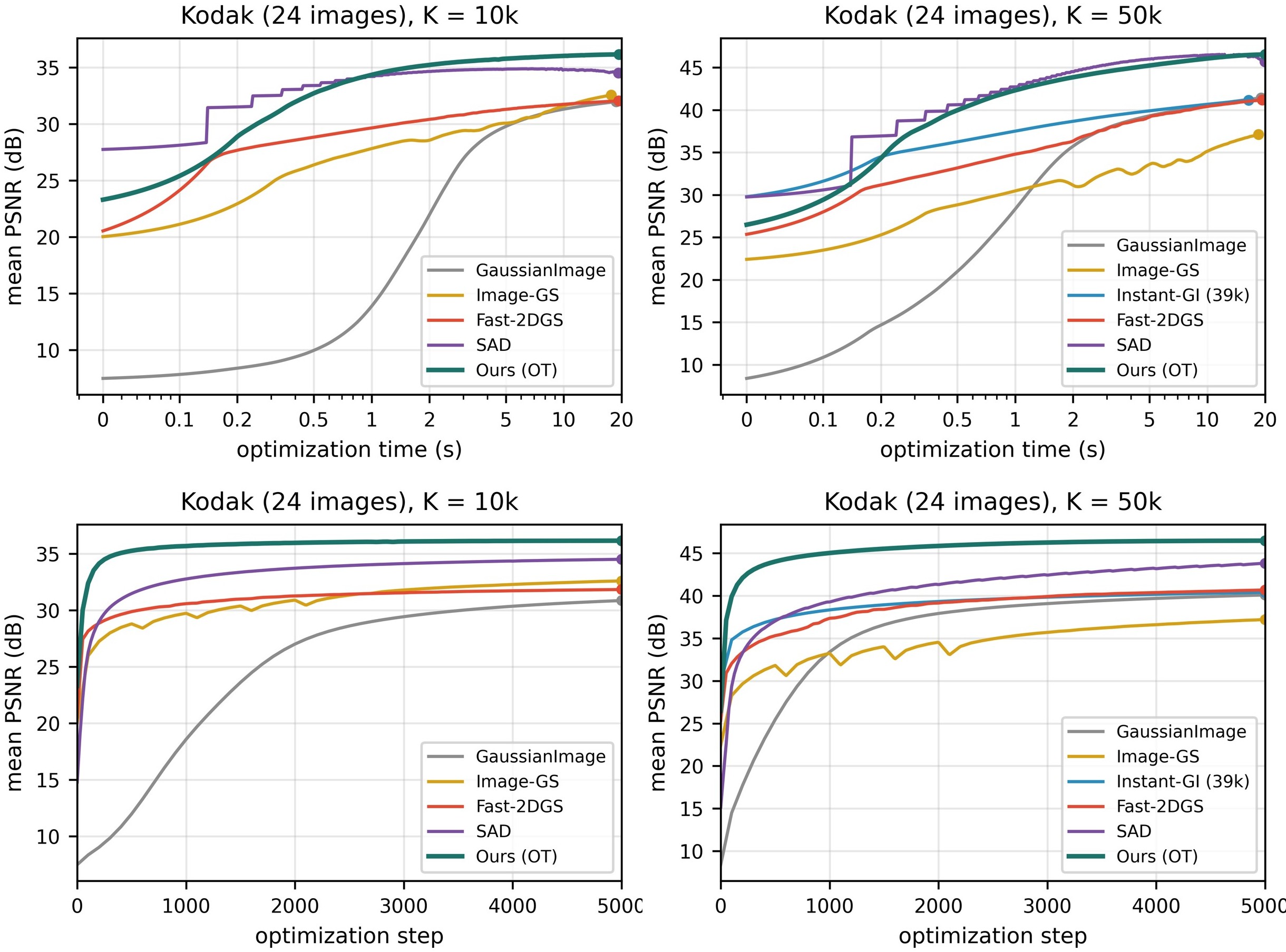}
\caption{Performance comparison on 24 Kodak images at Gaussian budgets of 10k (left) and 50k (right). The upper row reports mean PSNR against optimization time, and the lower row reports mean PSNR over 5,000 optimization steps.}
\label{fig:bench}
\end{figure}

\subsection{Performance Comparison}
\label{sec:5.2}
We first report mean PSNR on Kodak images against elapsed time and fitting steps at nominal primitive budgets of 10k and 50k. As shown in Figure~\ref{fig:bench}, SAD achieves higher PSNR during the early stages of the timing comparison, while our method achieves higher PSNR at matched fitting steps. Our pipeline achieves the highest final mean PSNR in both budget settings. 

\begin{table}[!h]
\centering\small
\caption{Mean PSNR (dB) at initialization and subsequent fitting checkpoints. MS-SSIM and LPIPS are reported after 5,000 fitting steps. $P$ = floats per primitive. Instant-GI determines its own primitive count.}
\label{tab:bench_step}
\begin{adjustbox}{width=1\linewidth}
\begin{tabular}{lrr|rrrrr|rr}
\toprule
Method & $K$ & $P$& Init & 500 & 1k & 3k & 5k & MS-SSIM & LPIPS \\
\midrule
\multicolumn{10}{c}{\emph{Kodak (24 photos, 768$\times$512), $K$ = 10k}}\\
GaussianImage & 10k & 8 & 7.49 & 11.98 & 18.58 & 29.42 & 30.85 & 0.9745 & 0.2114 \\
Image-GS & 10k & 8 & 20.03 & 28.79 & 29.72 & 31.78 & 32.59 & 0.9768 & 0.1766 \\
Fast-2DGS & 10k & 8 & 20.56 & 29.87 & 30.57 & 31.53 & 31.83 & 0.9768 & 0.1181 \\
SAD & 10k & 10 & 14.80 & 31.47 & 32.76 & 34.12 & 34.50 & \textbf{0.9872} & \textbf{0.0788} \\
Ours (OT) & 10k & 9 & \textbf{23.31} & \textbf{35.25} & \textbf{35.67} & \textbf{36.07} & \textbf{36.14} & 0.9872 & 0.0941 \\
\midrule
\multicolumn{10}{c}{\emph{Kodak (24 photos, 768$\times$512), $K$ = 50k}}\\
GaussianImage & 50k & 8 & 8.39 & 25.45 & 33.40 & 39.09 & 40.10 & 0.9970 & 0.0084 \\
Image-GS & 50k & 8 & 22.41 & 31.83 & 33.25 & 35.70 & 37.22 & 0.9929 & 0.0497 \\
Instant-GI & 39k& 8 & \textbf{29.79} & 37.23 & 38.35 & 39.84 & 40.42 & 0.9957 & 0.0503 \\
Fast-2DGS & 50k & 8 & 25.36 & 35.32 & 37.36 & 39.92 & 40.68 & 0.9974 & 0.0180 \\
SAD & 50k & 10 & 15.16 & 37.04 & 39.27 & 42.43 & 43.83 & 0.9983 & 0.0098 \\
Ours (OT) & 50k & 9 & 26.49 & \textbf{44.03} & \textbf{45.04} & \textbf{46.27} & \textbf{46.48} & \textbf{0.9987} & \textbf{0.0075} \\
\midrule
\multicolumn{10}{c}{\emph{DanbooRegion (24 largest test illustrations), $K$ = 10k}}\\
GaussianImage & 10k & 8 & 4.50 & 5.37 & 6.88 & 17.73 & 22.92 & 0.8765 & 0.3897 \\
Image-GS & 10k & 8 & 11.95 & 23.72 & 25.25 & 28.40 & 29.12 & 0.9670 & 0.1081 \\
Fast-2DGS & 10k & 8 & 9.14 & 22.45 & 23.61 & 25.49 & 26.41 & 0.9436 & 0.1353 \\
SAD & 10k & 10 & 9.51 & 26.76 & 29.08 & 31.64 & 32.39 & \textbf{0.9842} & \textbf{0.0368} \\
Ours (OT) & 10k & 9 & \textbf{16.97} & \textbf{32.64} & \textbf{33.41} & \textbf{33.98} & \textbf{34.07} & 0.9842 & 0.0379 \\
\midrule
\multicolumn{10}{c}{\emph{DanbooRegion (24 largest test illustrations), $K$ = 50k}}\\
GaussianImage & 50k & 8 & 5.12 & 11.25 & 20.73 & 31.36 & 33.48 & 0.9906 & 0.0439 \\
Image-GS & 50k & 8 & 15.97 & 29.58 & 31.61 & 35.51 & 37.13 & 0.9958 & 0.0158 \\
Instant-GI & 171k& 8 & \textbf{30.34} & 40.67 & 42.06 & 43.93 & 44.67 & \textbf{0.9993} & \textbf{0.0017} \\
Fast-2DGS & 50k & 8 & 18.76 & 32.20 & 34.80 & 36.71 & 37.37 & 0.9961 & 0.0092 \\
SAD & 50k & 10 & 9.57 & 33.64 & 36.57 & 39.97 & 41.37 & 0.9985 & 0.0026 \\
Ours (OT) & 50k & 9 & 21.02 & \textbf{42.91} & \textbf{43.76} & \textbf{44.60} & \textbf{44.74} & 0.9991 & 0.0019 \\
\bottomrule
\end{tabular}
\end{adjustbox}
\end{table}

Table~\ref{tab:bench_step} reports the full results of reconstruction quality under a fixed number of optimization steps at native resolutions. 
Our pipeline achieves the highest mean PSNR at every reported fitting checkpoint among methods with matched primitive counts.
The comparison with SAD highlights the value of this early advantage. Despite SAD's advances in representation and rendering, our method exceeds its PSNR at 5,000 fitting steps after only 500 steps.
These results demonstrate the fitting efficiency of the resulting Gaussian representation. The contribution of OT initialization is further examined under identical fitting conditions.

\begin{figure*}[htbp]
\centering
\includegraphics[width=\textwidth]{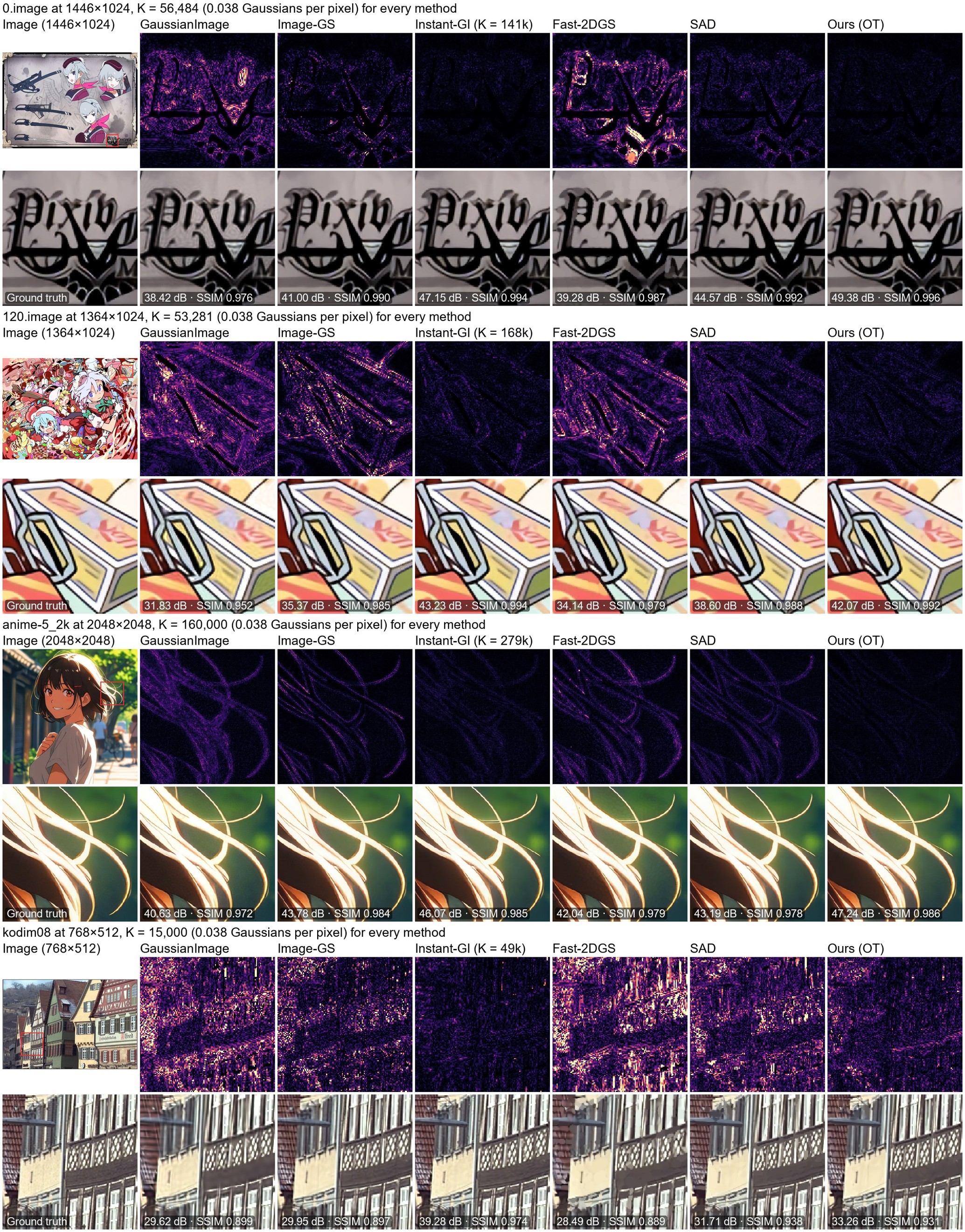}
\caption{Selected reconstruction comparisons. The first two samples are from DanbooRegion, the third from Image-GS Anime, and the last from Kodak.}
\label{fig:grid_1}
\end{figure*}

\begin{figure*}[htbp]
\centering
\includegraphics[width=\textwidth]{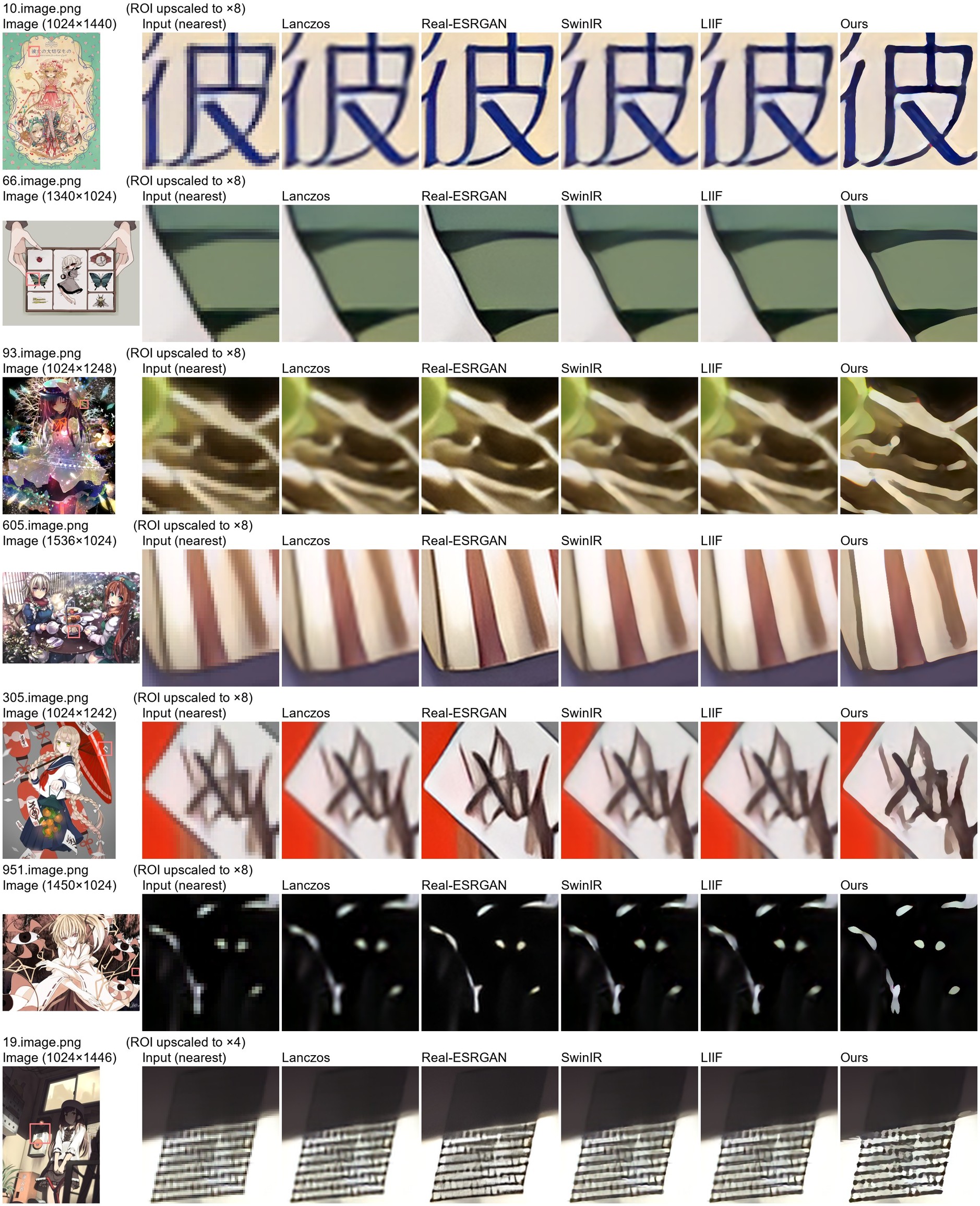}
\caption{Selected upscaling comparison on the DanbooRegion test set.}
\label{fig:grid_2}
\end{figure*}

\begin{figure}[htbp]
\centering
\includegraphics[width=\linewidth]{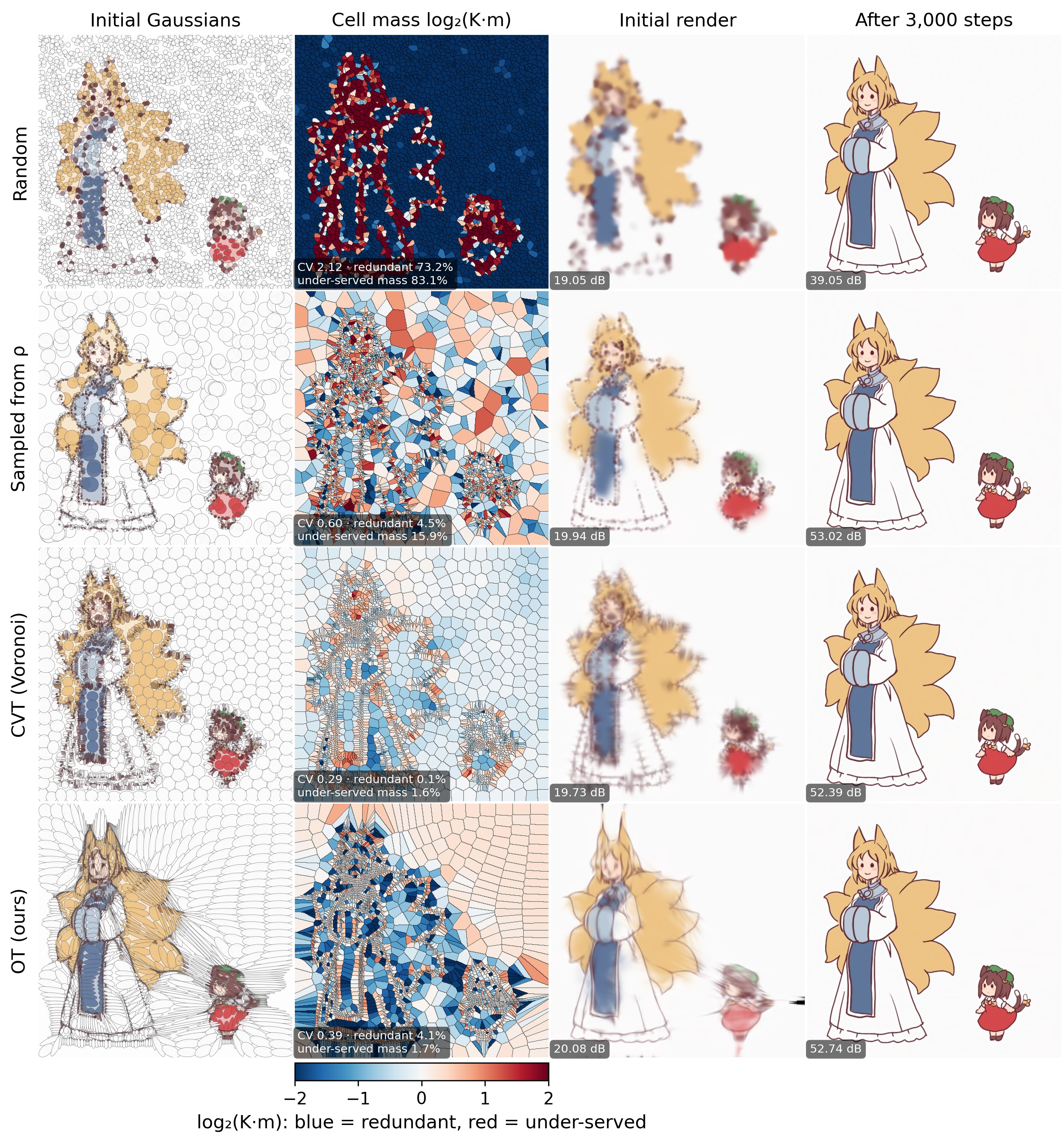}
\caption{Comparison of four initialization strategies with $K=4,096$. The last three use the same importance density $\rho$. Cell masses are visualized as $\log_2(Km_i)$, where $m_i$ denotes the importance mass within the Voronoi cell of Gaussian $i$, where blue and red indicate lower and higher masses, respectively, and white indicates the average share.}
\label{fig:init}
\vspace{-0.25in}
\end{figure}

\subsection{Qualitative Assessment}
We select images from all three datasets to examine the quality difference between methods.
As shown in Figure~\ref{fig:grid_1}, we compare each reconstruction at its native resolution with a nominal budget of 0.038 primitives per pixel, except for Instant-GI, which determines its own primitive count.
In the DanbooRegion example, our method reproduces the lettering and fine decorative outlines with fewer visible boundary distortions. The corresponding error maps show reduced discrepancies around these structures. 
In the Image-GS Anime example, our method more closely follows the thin highlighted hair contours, preserving their curvature and separation. 
The Kodak example extends the comparison to photographic structures, including closely spaced window frames and facade details. Our method achieves higher PSNR than the baselines with the same primitive budget, while Instant-GI obtains higher PSNR using approximately 49k primitives compared with our 15k.
For a $2048\times2048$ image with $K=160,000$, OT initialization takes 0.27\,s and requires approximately 642 MB of GPU memory on an RTX 4090, and the fitting stage requires additional 517 MB of GPU memory.

\subsection{Evaluation on Upscaling}
We further test the proposed geometry-aware upscaling performance on other DanbooRegion illustrations~\cite{zhang2020danbooregion}. 
We compare against other existing upscaling methods including Real-ESRGAN (RealESRGAN\_x4plus)~\cite{wang2021realesrgan}, SwinIR (classical SR, SwinIR-M trained on DF2K)~\cite{liang2021swinir}, LIIF (RDN encoder)~\cite{chen2021liif} and Lanczos interpolation~\cite{duchon1979lanczos}. 
Baselines run with their official code, weights, and default settings. 
Our Gaussians are fitted once per image with 3,000 steps and rendered with the edges of Sec.~\ref{sec:upscale} ($e=1.4$ output pixels). We apply 100,000 Gaussians for better performance on upscaling.

Figure \ref{fig:grid_2} highlights the upscaling characteristics of our method. A single fit supports arbitrary output resolutions without refitting or a pretrained model. Compared to Lanczos, SwinIR, and LIIF in the displayed examples, our method maintains sharper contours at high magnification, with edge transitions remaining consistent.
Real-ESRGAN provides the strongest overall perceptual quality in these examples, particularly in intricate regions, but also introduces visible noise and changes in stroke appearance. Its selected model operates at a fixed native scale, requiring additional resampling for other output factors. Our method instead combines a single image-specific fit with direct arbitrary-scale rendering and explicit control of display sharpness. 

\subsection{Initialization Comparison}
Figure~\ref{fig:init} illustrates the geometric differences between four initialization strategies under identical fitting conditions. Compared with independent importance sampling, both Centroidal Voronoi Tessellation (CVT) and OT provide more balanced spatial allocations. CVT produces the most balanced cell masses, while OT achieves the highest initial PSNR. After 3,000 fitting steps, importance sampling achieves a slightly higher PSNR than OT (53.02 vs.\ 52.74\,dB) in this case. 
These observations suggest that cell mass balance alone does not characterize the quality of a Gaussian initialization.

\begin{table}[t]
\centering\small
\caption{Mean PSNR (dB) after 5,000 fitting steps under identical fitting conditions, evaluated on 24 images per dataset.}
\label{tab:layouts}
\setlength{\tabcolsep}{3.2pt}
\begin{tabular}{lcccccc}
\toprule
 & \multicolumn{3}{c}{Kodak} & \multicolumn{3}{c}{DanbooRegion}\\
\cmidrule(lr){2-4}\cmidrule(lr){5-7}
Layout & 2k & 10k & 50k & 2k & 10k & 50k\\
\midrule
Random & 28.43 & 33.76 & 45.00 & 22.44 & 31.12 & 42.67\\
Importance& 29.50 & 35.79 & 46.41 & 23.15 & 33.50 & 44.61\\
i.i.d. from $\rho$ & 29.67 & 35.99 & 46.16 & 23.23 & 33.66 & 44.56\\
CVT & 29.76 & 36.08 & \textbf{46.55} & 23.32 & 33.85 & 44.66\\
OT & \textbf{29.82} & \textbf{36.14} & 46.48 & \textbf{23.45} & \textbf{34.07} & \textbf{44.74}\\
\bottomrule
\end{tabular}
\vspace{-0.15in}
\end{table}

To further examine the effect of initialization, we compare five initial layouts under identical fitting conditions, and we distinguish conventional importance sampling from independent sampling of the exact target density $\rho$ used by OT.
As reported in Table~\ref{tab:layouts}, OT consistently improves mean PSNR over independent sampling from the same importance density across the evaluated datasets and primitive budgets. Its reconstruction quality is comparable to or higher than that of CVT. These results demonstrate the effectiveness of geometric organization beyond importance-based allocation.

\section{Conclusion}
\label{sec:conclusion}

Our optimal transport formulation jointly determines Gaussian positions and shapes through deformation, giving subsequent fitting a more effective geometric starting point. 
Under identical fitting conditions, OT improves reconstruction quality over independent sampling from the same importance density. 
Furthermore, we explored geometry-aware upscaling to fully release the potential of continuous image representation.
Future work will investigate blending rules and accurate shape gradients for the renderer to better accommodate dense, overlapping Gaussians. Studying these rendering choices alongside spatial initialization may further improve reconstruction quality and fitting efficiency.
Moreover, we will investigate how continuous image representations can improve efficiency and interpretability in generative modeling and multimodal understanding compared with raster images.

{
    \small
    \bibliographystyle{ieeenat_fullname}
    \bibliography{ref}
}

\end{document}